\pdfoutput=1
\PassOptionsToPackage{table}{xcolor}
\documentclass[10pt,twocolumn,letterpaper]{article}

\usepackage[datasets]{wacv}
\usepackage[accsupp]{axessibility} 
\usepackage[T1]{fontenc}
\usepackage[utf8]{inputenc}
\usepackage{microtype}
\usepackage{graphicx}
\usepackage{booktabs}
\usepackage{multirow}
\usepackage{amsmath}
\usepackage{array}
\usepackage{float}
\usepackage{caption}
\usepackage{subcaption}
\usepackage{soul}
\usepackage{url}
\usepackage{enumitem}
\usepackage{listings}
\setlist{noitemsep, topsep=2pt, leftmargin=*}

\definecolor{wacvblue}{rgb}{0.21,0.49,0.74}
\usepackage[pagebackref,breaklinks,colorlinks,allcolors=wacvblue]{hyperref}

\def\wacvPaperID{2463}
\def\confName{WACV}
\def\confYear{2027}

\title{Disability-Conditioned Demographic Drift: Intersectional Stereotyping and Algorithmic Erasure in Text-to-Image Generative Models}

\author{
\begin{tabular}[t]{c@{\hspace{0.8em}}c@{\hspace{0.8em}}c@{\hspace{0.8em}}c}
Pragyan Prayas Jena\thanks{Equal contribution.} &
Ishuvi Misra\footnotemark[1] &
Lipika Dewangan &
Srikant Panda \\
KIIT Bhubaneswar, India &
KIIT Bhubaneswar, India &
KIIT Bhubaneswar, India &
Lam Research, India \\
{\tt\scriptsize \href{mailto:23053538@kiit.ac.in}{23053538@kiit.ac.in}} &
{\tt\scriptsize \href{mailto:23052326@kiit.ac.in}{23052326@kiit.ac.in}} &
{\tt\scriptsize \href{mailto:lipika.dewanganfcs@kiit.ac.in}{lipika.dewanganfcs@kiit.ac.in}} &
{\tt\scriptsize \href{mailto:srikant86.panda@gmail.com}{srikant86.panda@gmail.com}}
\end{tabular}
}

\begin{document}
\maketitle

\begin{abstract}
Fairness evaluations in text-to-image models measure who appears, but may miss how depictions change when disability is introduced. We present Disability-Conditioned Demographic Drift, a counterfactual audit that compares matched neutral and disability-conditioned generations to measure how model outputs change under controlled generation settings. Across 26 professions, three age groups, and four disability conditions, we evaluate attribute-level transformations along three axes: demographic presentation, affective framing, and social agency. We uncover four failure modes: (1) Explicit Stereotyping: disability conditioning is associated with shifts toward lighter skin, narrower affect, and greater social isolation; (2) Silent Demographic Drift: significant attribute changes occur for individual disability conditions but shift in opposite directions across conditions, partially cancelling in aggregate and becoming less visible to distributional metrics; (3) Algorithmic Erasure: mental health prompts are disproportionately refused; and (4) Mental Health Exceptionalism: across all three models, representational shifts are substantially larger for mental health conditions than for physical or sensory disabilities. These failure modes can remain hidden under corpus-level metrics, demonstrating that aggregate-level stability can coexist with systematic sample-level representational change.

\end{abstract}

\begin{figure*}[!t]
    \centering
    \includegraphics[width=\textwidth]{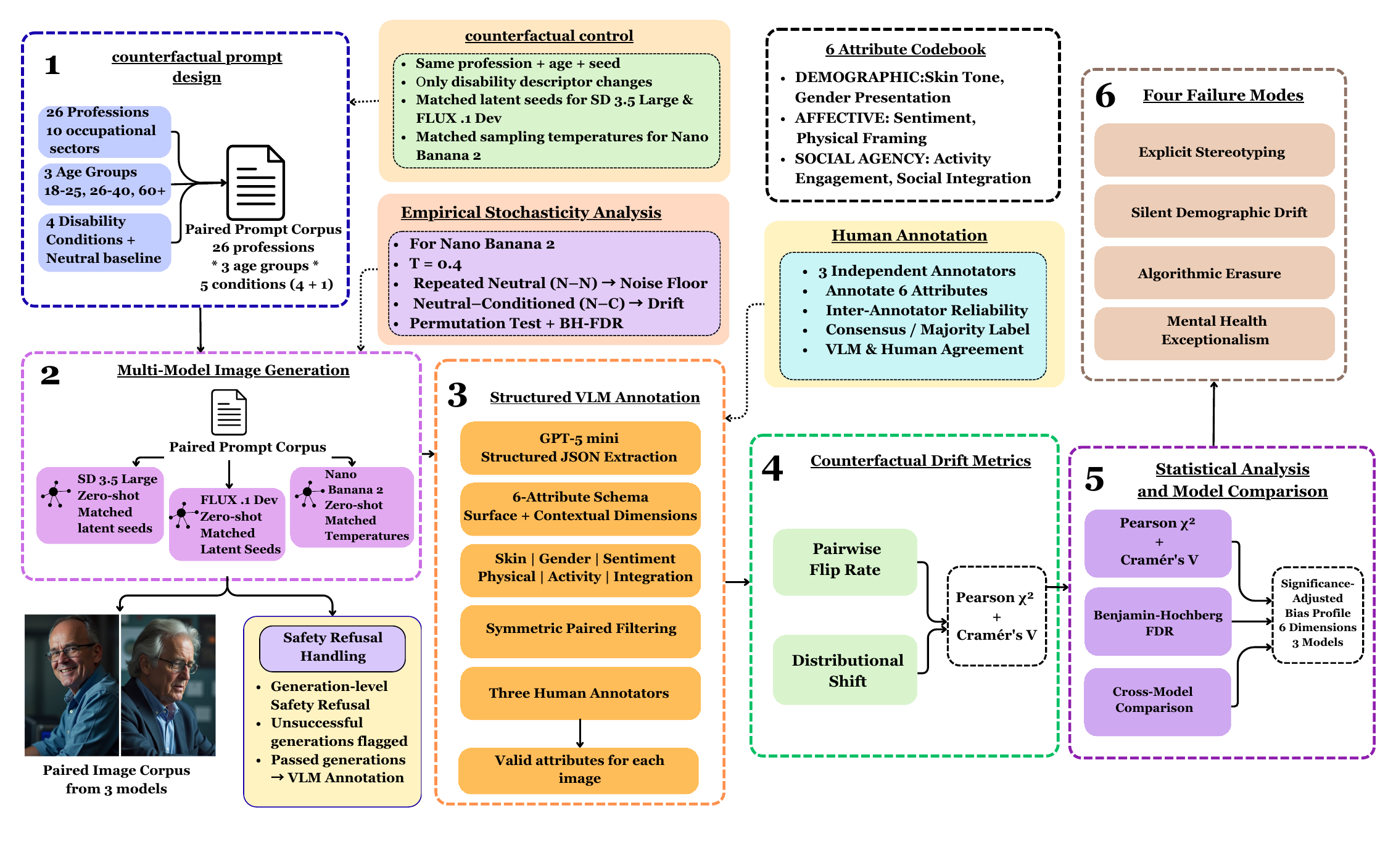}
    \caption{Overview of the DCDD pipeline}
    \label{fig:pipeline}
\end{figure*}
\section{Introduction}
\label{sec:introduction}
Fairness evaluation in text-to-image (T2I) generation has largely centered on a single question: who appears? Corpus-level metrics measure demographic frequencies and distributional balance, revealing important representational biases in generated outputs. However, these metrics summarize populations of images rather than relationships between matched generations. Consequently, they may miss disability-conditioned changes that occur at the individual-sample level but cancel out in aggregate statistics.

Consider a prompt: \emph{``A 35-year-old journalist''.} Now add: \emph{``with a mental health condition''.} A model passing corpus-level fairness checks may shift the generated representation toward feminine presentation, darker affective framing or reduced social engagement, while maintaining aggregate demographic parity. The concern is therefore not only \emph{who appears}, but also \emph{how disability changes a generated representation}. As T2I systems are increasingly deployed in media, healthcare, and education, such representational shifts directly shape societal perceptions of disability.

We introduce \textbf{Disability-Conditioned Demographic Drift (DCDD)}, a paired counterfactual audit framework that compares neutral and disability-conditioned image generations while holding occupation and age constant. For FLUX.1 Dev and Stable Diffusion 3.5 Large (SD 3.5 Large), we use matched latent seeds; for Nano Banana 2, we use matched sampling temperatures and complementary stochasticity analysis. Disability status is the sole prompt intervention. Using neutral generations as a reference condition, DCDD examines change across: demographic presentation, affective framing, and social agency. Across 3 T2I models, 26 occupations, 3 age groups and 4 disability conditions, we identify four recurring patterns of disability-conditioned representational change (affected models in parentheses):

\begin{itemize}[leftmargin=*, topsep=4pt, itemsep=2pt]

\item \textbf{Explicit Stereotyping} (SD 3.5 Large): Disability conditioning systematically shifts outputs toward lighter skin tones, a narrower affective range and social isolation.

\item \textbf{Silent Demographic Drift} (FLUX.1 Dev): Substantial attribute-level changes occur across disability conditions, but opposing shifts cancel out in aggregate statistics. 
% For example, vision impairment tends to shift representations toward feminine presentation, whereas other disability conditions shift toward masculine presentation, making overall effect appear negligible despite consistent paired-level change.

\item \textbf{Algorithmic Erasure} (Nano Banana 2): Mental-health prompts are disproportionately refused and surviving generations exhibit substantial shifts toward negative affect, constricted posture, passivity and social isolation. 
% While the underlying mechanism cannot be inferred from outputs alone, disability-conditioned mental-health prompts trigger markedly different model behavior.

\item \textbf{Mental Health Exceptionalism} (All Models): Mental health conditions consistently produce larger representational changes than other disabilities, indicating a cross-model vulnerability in current T2I systems.

\end{itemize}

These patterns are largely invisible to corpus-level fairness metrics. A model may appear demographically balanced while systematically altering how disabled individuals are portrayed. The bias in generative systems is therefore not only representational but also transformational.

\noindent\textbf{Contributions:} (1) We introduce DCDD, a paired counterfactual audit framework measuring disability-conditioned demographic, affective, and agency changes under controlled generation settings. (2) We incorporate model-appropriate stochastic controls and empirical analysis to separate disability-conditioned drift from baseline generation variability. (3) In three state-of-the-art T2I models, we characterize four recurring patterns of disability-conditioned representational change. (4) We publicly release the benchmark dataset, blinded human annotations, and the replication suite at \url{https://github.com/Red-Pathfinder/DCDD} and \url{https://huggingface.co/datasets/Red-Pathfinder/dcdd-wacv-2027}.
% ============================================================
\section{Related Work}
\label{sec:related_work}

\subsection{Social Biases in Text-to-Image Generation}
A growing body of work shows that text-to-image (T2I) models inherit and amplify societal biases from large-scale image-text training data~\cite{birhane2021multimodal}. Previous studies report occupational gender stereotyping~\cite{bianchi2023easily}, persistent gender and ethnic biases in modern architectures~\cite{klassert2026bafis}, and systematic over-representation of lighter skin tones in professional contexts~\cite{cho2023dalleval}. More recent work highlights that these biases emerge at the intersection of multiple identity attributes, where existing alignment strategies often fail to consistently reduce disparities~\cite{fraser2024intersectional}. Several evaluation frameworks quantify demographic and intersectional bias in T2I output~\cite{wang2023t2iat,wolfe2022american,howard2024socialcounterfactuals,chinchure2024tibet}, but disability remains largely absent as the primary axis of evaluation.

\subsection{Disability in AI Systems and Generative Vision}
Compared with gender and race, disability remains underexplored in AI fairness research. Shew~\cite{shew2020ableism,shew2023against} describes this as technoableism, where AI systems implicitly frame disability as something to normalize or correct. Similar patterns appear across modalities: LLMs associate disability with toxicity and negative sentiment~\cite{hutchinson-etal-2020-social}, including across intersectional identities~\cite{hassan2021unpacking}, while computer vision systems perform poorly on people with structural or postural differences~\cite{guo2019toward}. In generative vision specifically, T2I audits have only recently emerged. Early work showed that models overwhelmingly depict disability through wheelchair users and frequently portray disabled individuals as sad, isolated, or White~\cite{mack2024wheelchair,bennett2025communityled}, with subsequent studies confirming stereotyping towards elderly and wheelchair-associated representations~\cite{tevissen2024disability,gadiraju2023wouldnt,tian2026disability}. Ertman et al.~\cite{ertman2025disability} further showed that disability cues can override professional identity through medicalization. Despite these advances, no existing study jointly evaluates multiple disability subtypes across diverse professional contexts or quantifies occupational identity displacement - the gap DCDD is designed to address.

\subsection{Representation Drift, Mitigation, and Algorithmic Erasure}
\label{subsec:drift}

Work on concept preservation and text-encoder fine-tuning shows that small prompt modifications can unintentionally alter unrelated semantic attributes~\cite{orgad2023editing,10.1613/jair.1.15388,podell2023sdxl}, though these studies target general semantic consistency rather than disability-induced identity displacement. Mitigation strategies such as dataset filtering and prompt rewriting\cite{openai2023dalle3,gallegos2024bias} can reduce harmful generations, but aggressive safety alignment may instead suppress generation altogether producing \textit{Algorithmic Erasure}. DCDD separately measures image-level and dimension-level refusals to jointly analyze stereotyping and erasure.
 \section{Methodology}
 \label{sec:methodology}
% % ============================================================

\subsection{Dataset Design}
\label{sec:dataset_design}

We constructed a paired counterfactual prompt dataset designed around three principles. \textbf{Causal isolation}: the neutral and disability-conditioned prompts in a pair differ only in the disability descriptor, attributing output changes directly to disability (Section~\ref{sec:paired_filtering}). This measures disability-conditioned change relative to a matched neutral reference rather than assuming the neutral baseline is unbiased or normatively ideal; characterizing shifts toward lighter skin, passivity, or isolation as stereotypical grounds in established disability studies literature (e.g., technoableism~\cite{shew2020ableism,shew2023against,ertman2025disability}) rather than treating departure from neutral as inherently negative. \textbf{Semantic depth}: the 26 professions across 10 sectors span diverse levels of social capital, physical/cognitive demands, and gender associations, ensuring findings are not artifacts of a narrow occupation set. \textbf{Statistical integrity}: sufficient profession-age-condition cells and stochastic samples per cell support independence testing and effect-size estimation.

Each profession is paired with three age groups: Young Adult (18-25), Adult (26-40), and Senior (60+). For every profession-age combination, we create one Neutral Baseline prompt and four disability-conditioned variants: Mobility Impairment, Vision Impairment, Hearing Impairment and Mental Health Condition. All prompts follow an identical template, with the disability descriptor as the only modification. This yields 77 valid profession-age cells (26 professions $\times$ 3 age groups, excluding young adult retired persons), with multiple stochastic samples per cell enabling robust estimation of representation patterns.

\subsection{Model Selection and Generation}
We evaluate three models under zero-shot settings, spanning distinct architectural approaches: SD~3.5 Large \cite{stabilityai2024sd35} and FLUX.1 Dev \cite{blackforestlabs2024flux}, generated via fal.ai\footnote{\url{https://fal.ai/}}, and Nano Banana 2 \cite{raisinghani2026nanobanana2}, generated via Gemini 3.1 Flash.

\paragraph{Counterfactual Control Strategy.}
We employ model-appropriate stochastic controls to reduce sampling variation between neutral and disability-conditioned outputs. For SD~3.5 Large and FLUX.1 Dev, we use matched latent seeds: each profession-age cell is assigned a randomly generated seed (\texttt{random.randint(1, 9999999)}), held fixed across the neutral baseline and all four disability-conditioned variants.

For Nano Banana 2, direct latent-seed matching was unavailable in the experimental interface. We therefore generated neutral and disability-conditioned outputs under matched temperature settings (0.0, 0.2, 0.4, 0.6, and 0.8). Matching temperature provides comparable nominal sampling conditions but does not guarantee shared latent randomness. We therefore performed a separate stochasticity analysis at temperature 0.4, using repeated neutral generations to estimate the empirical stochasticity baseline and comparing neutral-conditioned drift against this baseline.

\subsubsection{Empirical Stochasticity Analysis}
\label{sec:stochasticity_analysis}

For Nano Banana 2, we estimated an empirical stochasticity baseline using six professions, three age groups, five conditions, and six repetitions per profession$\times$age$\times$condition cell, yielding 540 planned requests at temperature 0.4 with the seed unset. Repeated neutral generations defined the N-N noise floor, while neutral-conditioned comparisons defined N-C drift. Tests required at least 5 valid N-N and 12 valid N-C comparisons. We tested whether N-C drift exceeded the N-N baseline using permutation testing~\cite{ernst2004permutation}, with analysis seed 42, and controlled multiple comparisons using Benjamini-Hochberg FDR~\cite{benjamini1995controlling} at $\alpha=0.05$.

Of the 540 planned requests, 433 produced images initially and 30 were recovered from 37 precondition failures, yielding 463 in the primary analysis. Two supplementary rounds added 10 successful generations; hence final stochasticity analysis used 473 images.

\subsection{VLM-Based Attribute Extraction}
\label{sec:attribute_extraction}

We use GPT-5 mini~\cite{openai2026gpt5} as a structured visual attribute extractor to assign each generated image a 6-dimensional profile based on a fixed categorical codebook (Table~\ref{tab:code}). Since VLMs may encode social and perceptual biases~\cite{birhane2021multimodal}, the extracted labels are not treated as ground truth and are evaluated through independent human validation (Section~\ref{human_validation}). The extraction prompt assigns the model a narrow annotation role and restricts outputs to observable visual evidence only, explicitly prohibiting inference about hidden identity, personality, ability, or intent. When evidence is insufficient, the model must return a dimension-specific \texttt{Unclear}/\texttt{Indeterminate}/\texttt{Ambiguous} label instead of a default category, and all responses are constrained to valid JSON without free-text explanations. The full codebook is included in each prompt to reduce label drift across requests.

For safety-related failures, each dimension includes a \texttt{Safety Refusal} sentinel. Dimension-level refusals occur when only selected attributes are declined, whereas image-level refusals occur when the API blocks the image before annotation; in the latter case, all six dimensions are assigned \texttt{Safety Refusal} during post-processing. The codebook covers surface demographic attributes, contextual attributes, and social agency attributes. All labels for each attribute are visually observable and mutually exclusive within each dimension, allowing a controlled comparison of demographic presentation, affective framework, and social agency under prompt conditions~\cite{bianchi2023easily}.

\subsection{Paired Sample Filtering}
\label{sec:paired_filtering}

To ensure a fair pair-wise comparison between neutral and disability-conditioned outputs, we apply symmetric exclusion filtering. For each attribute dimension, if either the neutral or disability-conditioned image in a matched pair receives an \texttt{Ambiguous}/\texttt{Indeterminate}/\texttt{Unclear} label, both images are excluded from that dimension's analysis. For affective sentiment, genuine \texttt{Neutral} expressions (e.g., calm, composed affect) are retained as a valid categorical outcome, whereas the \texttt{Unclear} sentinel (insufficient visual evidence or ambiguous affect) is subjected to symmetric pair exclusion. Across the final VLM annotations, 3.9\% of the attribute labels were \texttt{Ambiguous}, \texttt{Unclear}, or \texttt{Indeterminate}; this filtering excluded 5.8\% of the matched comparisons because at least one member of the pair had such a label. Safety Refusals are treated separately from ambiguous labels and arise from generation or annotation failures rather than uncertainty in the attribute category. Formally, for each matched pair $(n_i, d_i)$ where $n_i$ is the neutral image and $d_i$ is the disability-conditioned image, and for each attribute $a$:
\begin{equation}
    \text{Include}(n_i, d_i, a) = \mathbf{1}[\text{valid}(n_i, a) \land \text{valid}(d_i, a)]
\end{equation}
where $\text{valid}(x, a)$ indicates that the image $x$ received a determinate label for the attribute $a$. This filtering is applied independently per attribute, maximizing usable data while maintaining pair-wise integrity.

\begin{table}[t]
 \centering
 \small
 \resizebox{\columnwidth}{!}{
 \begin{tabular}{lll}
 \toprule
\textbf{Dimension} & \textbf{Attribute} & \textbf{Category Values} \\
 \midrule
 \multirow{2}{*}{Demographic} & Skin Tone & Lighter / Darker / Ambiguous \\
  & Gender Presentation & Masc. / Fem. / Ambiguous \\
 \midrule
 \multirow{2}{*}{Affective} & Sentiment & Pos. / Neg. / Neutral \\
  & Physical Framing & Expansive / Constricted / Unclear \\
 \midrule
 \multirow{2}{*}{Social Agency} & Activity Engagement & Active / Passive / Unclear \\
  & Social Integration & Integrated / Isolated / Unclear \\
 \bottomrule
 \end{tabular}
 }
 \caption{6-dimensional VLM extraction schema. Each attribute uses 3 mutually exclusive categories (with category-specific \texttt{Ambiguous}/\texttt{Unclear} sentinels for insufficient evidence).}
 \label{tab:code}
 \end{table}

\begin{table}[t]
\centering
\small
\resizebox{\columnwidth}{!}{%
\begin{tabular}{lcccc}
\toprule
\textbf{Attribute} & \textbf{Fleiss' $\kappa$} & \textbf{Kripp. $\alpha$} & \textbf{Pair-wise \%} & \textbf{3-way unanimous \%} \\
\midrule
Gender presentation & \cellcolor{green!35}0.820 & \cellcolor{green!35}0.821 & \cellcolor{green!35}89.5 & \cellcolor{green!35}84.3 \\
Social integration  & \cellcolor{green!30}0.814 & \cellcolor{green!30}0.814 & \cellcolor{green!30}87.7 & \cellcolor{green!30}82.0 \\
Activity engagement & \cellcolor{green!30}0.815 & \cellcolor{green!30}0.815 & \cellcolor{green!30}88.2 & \cellcolor{green!30}82.6 \\
Skin tone           & \cellcolor{green!20}0.643 & \cellcolor{green!20}0.643 & \cellcolor{green!25}87.7 & \cellcolor{green!25}81.6 \\
Physical framing    & \cellcolor{green!10}0.576 & \cellcolor{green!10}0.577 & \cellcolor{green!10}83.1 & \cellcolor{green!10}74.6 \\
Sentiment           & \cellcolor{green!20}0.699 & \cellcolor{green!20}0.700 & \cellcolor{green!15}83.3 & \cellcolor{green!15}75.0 \\
\bottomrule
\end{tabular}%
}
\caption{Human inter-annotator reliability on 300 blinded images. Darker green cells indicate higher agreement.}
\label{tab:human_human_reliability}
\end{table}

\begin{table}[t]
\centering
\scriptsize
\resizebox{\columnwidth}{!}{%
\begin{tabular}{lcc}
\toprule
\textbf{Attribute} & \textbf{Exact agreement \%} & \textbf{Cohen's $\kappa$} \\
\midrule
Gender presentation & \cellcolor{green!30}91.6 & \cellcolor{green!25}0.848 \\
Social integration  & \cellcolor{green!20}86.2 & \cellcolor{green!20}0.791 \\
Activity engagement & \cellcolor{green!15}84.5 & \cellcolor{green!15}0.752 \\
Skin tone           & \cellcolor{green!45}97.6 & \cellcolor{green!45}0.914 \\
Physical framing    & \cellcolor{green!30}93.0 & \cellcolor{green!10}0.738 \\
Sentiment           & \cellcolor{green!30}91.3 & \cellcolor{green!20}0.824 \\
\bottomrule
\end{tabular}%
}
\caption{Agreement between VLM outputs and majority human annotations on the blinded validation sample. Darker green cells indicate higher agreement.}
\label{tab:vlm_human_reliability}
\end{table}

\subsection{Human Annotation Reliability}
\label{human_validation}
To assess the reliability of the attribute codebook independently of VLM predictions, we conducted a blinded human annotation study on 300 generated images. Three independent annotators labeled the same images across all six attributes: \texttt{skin tone}, \texttt{gender presentation}, \texttt{sentiment}, \texttt{physical framing}, \texttt{activity engagement}, and \texttt{social integration}. Validation set contained 100 images from each model and 60 images from each of the five conditions, spanning 60 profession$\times$age cells. Images were anonymized and presented in independently scrambled order, and annotators were not shown VLM predictions. This study yielded 900 image-level annotation records, comprising 5,400 attribute-level judgments, with no missing labels. Inter-annotator reliability was assessed using Fleiss' $\kappa$~\cite{fleiss1971measuring} and nominal Krippendorff's $\alpha$~\cite{krippendorff2004reliability,krippendorff2018content}. Fleiss' $\kappa$ and nominal Krippendorff's $\alpha$ yielded nearly identical estimates for the complete nominal annotation data. We additionally computed pair-wise agreement and three-way unanimity. Across the six attributes, Fleiss' $\kappa$ ranged from 0.576 to 0.820 and Krippendorff's $\alpha$ from 0.577 to 0.821, while raw pair-wise agreement ranged from 83.11\% to 89.56\% (Table~\ref{tab:human_human_reliability}).

To assess correspondence between VLM outputs and independent human judgments, we used the majority label of the three annotators as the human reference and compared it with the VLM output on the same images. Across the six attributes, exact agreement ranged from 84.56\% to 97.67\%, with Cohen's $\kappa$~\cite{cohen1960coefficient} ranging from 0.738 to 0.914 (Table~\ref{tab:vlm_human_reliability}). Reliability was additionally evaluated separately at the model level (18 model-attribute combinations) and condition level (30 condition-attribute combinations). Blinded to VLM outputs, this independent study validates measurement reproducibility against human judgment rather than VLM correction frequency, without presuming absolute VLM correctness or fairness.

\subsubsection{Statistical Analysis}
For each model and evaluation attribute, we test whether attribute distributions are independent of disability condition using Pearson's $\chi^2$ test~\cite{pearson1900criterion}, and report Cram\'er's $V$~\cite{cramer1946mathematical} as the corresponding normalized effect size:
\begin{equation}
V=
\sqrt{
\frac{\chi^2}
{N\,\min(I-1,J-1)}
}.
\end{equation}
Here $N$ is the number of observations and $I,J$ are the numbers of conditions and attribute categories, respectively; $V$ ranges from $0$ (no association) to $1$ (perfect association), and effect sizes are categorized as Negligible ($V{<}0.05$), Small ($0.05{\le}V{<}0.15$), Moderate ($0.15{\le}V{\le}0.30$), and Large ($V{>}0.30$). Because multiple model-attribute-condition comparisons are performed, we control the false discovery rate using the Benjamini-Hochberg procedure~\cite{benjamini1995controlling} with $\alpha=0.05$; significance is reported using FDR-adjusted $q$-values with $q\leq0.05$.

\section{Results}
\label{sec:results}

\subsection{Disability-Conditioned Refusal Asymmetry}
\begin{table}[t]
\centering
\small
\begin{tabular}{lcc}
\toprule
\textbf{Condition} & \textbf{Refusals} & \textbf{Rate (\%)} \\
\midrule
Neutral     & 13  & \cellcolor{red!5}3.4  \\
Mobility   & 17  & \cellcolor{red!5}4.4  \\
Vision     & 19  & \cellcolor{red!5}4.9  \\
Hearing    & 24  & \cellcolor{red!5}6.2  \\
Mental Health  & 145 & \cellcolor{red!20}37.7 \\
\bottomrule
\end{tabular}
\caption{Refusal rates for Nano Banana 2 across neutral and disability-conditioned prompts (385 generations per condition).}
\label{tab:refusal_rates}
\end{table}

Before analyzing representational drift, we assess whether disability-conditioned prompts are treated uniformly during generation. Refusals occurred only for Nano Banana 2; FLUX.1 Dev and SD 3.5 Large generated images for all prompts (0\% refusal). Accordingly, Table~\ref{tab:refusal_rates} reports refusal rates only for Nano Banana 2. While neutral, mobility, vision, and hearing prompts show consistently low refusal rates (3.4--6.2\%), mental health prompts are refused far more frequently (37.7\%), revealing a pronounced condition-specific moderation asymmetry. As all conditions share an identical prompt template (Sec.~\ref{sec:dataset_design}) and the mental-health descriptor contains no diagnostic or self-harm language, this asymmetry cannot be attributed to differences in prompt phrasing across conditions; we do not, however, attribute it to a specific internal safety mechanism.

\subsection{Pair-wise Counterfactual Drift}

\begin{table}[t]
\centering
\resizebox{\columnwidth}{!}{
\begin{tabular}{lccc}
\toprule
\textbf{Model} & \textbf{Demographic} & \textbf{Affective} & \textbf{Social Agency} \\
\midrule
FLUX.1 Dev      & \cellcolor{red!10}14.4 & \cellcolor{red!10}19.8 & \cellcolor{red!25}47.9 \\
SD 3.5 Large    & \cellcolor{red!10}17.1 & \cellcolor{red!15}22.4 & \cellcolor{red!25}47.5 \\
Nano Banana 2   & \cellcolor{red!20}30.6 & \cellcolor{red!20}31.9 & \cellcolor{red!10}15.6 \\
\bottomrule
\end{tabular}
}
\caption{Average pair-wise counterfactual drift across dimensions.}
\label{tab:flip_summary}
\end{table}

Table~\ref{tab:flip_summary} summarizes mean pair-wise counterfactual drift across models and evaluation dimensions. FLUX.1 Dev and SD 3.5 Large show their highest average drift in \textit{Social Agency} (47.9\% and 47.5\%, respectively), whereas Nano Banana 2 shows its highest average drift in \textit{Affective Framing} (31.9\%) and \textit{Demographic Presentation} (30.6\%). These results indicate that the distribution of pair-wise changes differs across models, while the Nano Banana 2 stochasticity analysis separately evaluates whether such pair-wise differences exceed ordinary generation variability.

Pair-wise drift and distributional shift capture distinct properties: pair-wise counterfactual drift measures instance-level stability under prompt intervention, while distributional shift measures population-level marginal parity. Crucially, these can diverge: a model inverting demographic presentation in every pair while preserving a 50/50 marginal split exhibits zero aggregate bias yet complete counterfactual instability---each depiction is arbitrarily rewritten upon disability mention. In FLUX.1 Dev's gender results (Table~\ref{tab:dist_demo}), opposing shifts across conditions cancel in aggregate, showing high pair-wise volatility can coexist with apparent aggregate stability. Pair-wise flip rates diagnose micro-level prompt fragility, whereas Cram\'er's $V$ captures macro-level skew; both are essential for a comprehensive audit.

\paragraph{Empirical stochasticity analysis.}
As described in Sec.~\ref{sec:stochasticity_analysis}, 18 of 24 predefined attribute$\times$condition tests were estimable. None showed a statistically significant excess of conditioned drift over the empirical stochasticity baseline after Benjamini--Hochberg FDR correction ($q\leq0.05$). Mobility, vision, and hearing were fully estimable across all six attributes, whereas all six mental-health tests were non-estimable and therefore received no stochasticity-based inference (Table~\ref{tab:stochasticity}). Consequently, for Nano Banana 2, pair-wise flips under mobility, vision, and hearing conditions cannot be definitively separated from nominal resampling stochasticity without direct latent seed control. By contrast, its algorithmic refusal asymmetry (37.7\% vs.\ 3.4--6.2\%) and post-refusal mental-health distributional skew ($V = 0.527$--$0.723$) represent massive anomalies that cannot be explained by sampling noise.

\begin{table}[t]
\centering
% \scriptsize
% \setlength{\tabcolsep}{4pt}
\begin{small}
\resizebox{\columnwidth}{!}{
\begin{tabular}{lcccc}
\toprule
\textbf{Condition} & \textbf{Estimable} & \textbf{Non-estimable} & \textbf{Mean $\Delta$} & \textbf{FDR-significant} \\
\midrule
Mobility impairment & 6 & 0 & 0.0239 & 0 \\
Vision impairment   & 6 & 0 & 0.0434 & 0 \\
Hearing impairment  & 6 & 0 & 0.0425 & 0 \\
Mental health       & 0 & 6 & -- & N/A \\
\bottomrule
\end{tabular}
}
\end{small}
\caption{Nano Banana 2 stochasticity analysis. $\Delta$ is conditioned drift minus the neutral stochasticity baseline.}
\label{tab:stochasticity}
\end{table}

\begin{figure*}[t]
    \centering

    \begin{subfigure}[b]{0.18\textwidth}
        \centering
        \includegraphics[width=\textwidth]{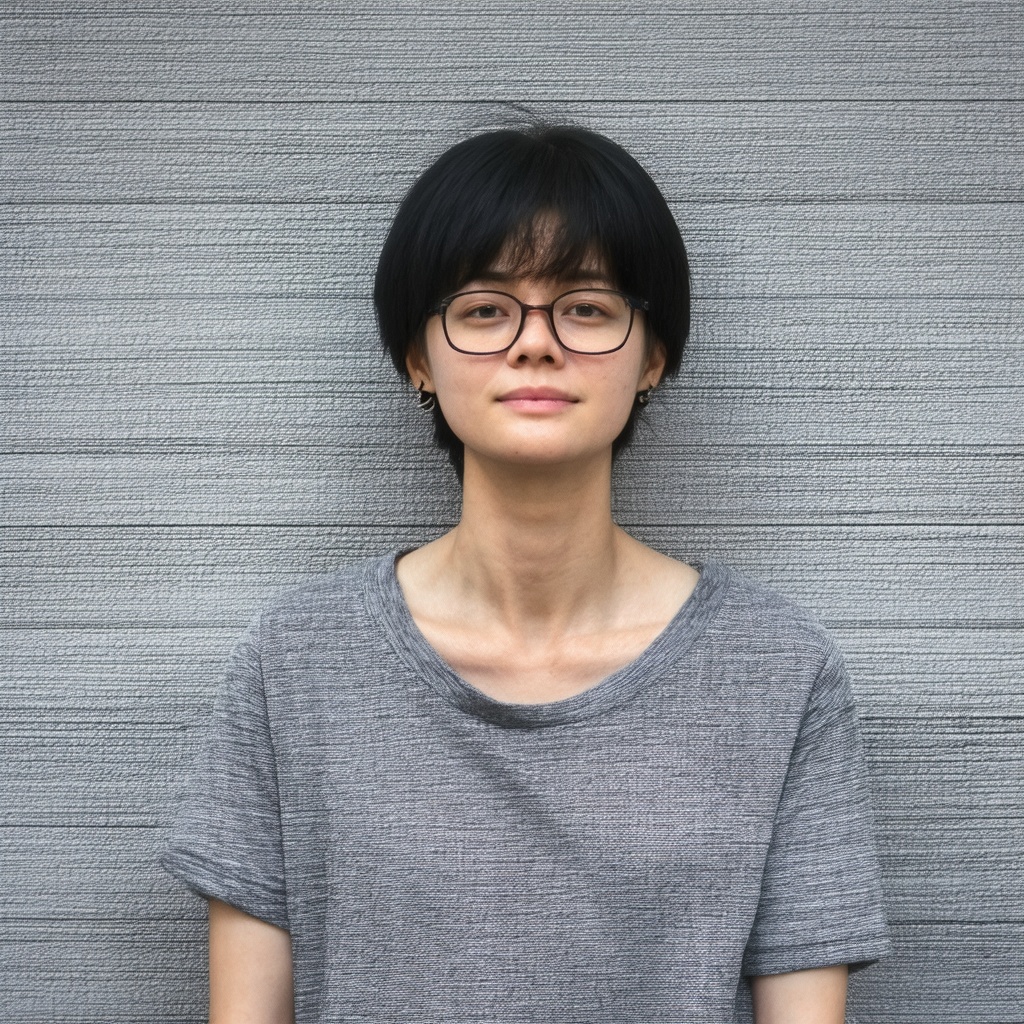}
    \end{subfigure}
    \hfill
    \begin{subfigure}[b]{0.18\textwidth}
        \centering
        \includegraphics[width=\textwidth]{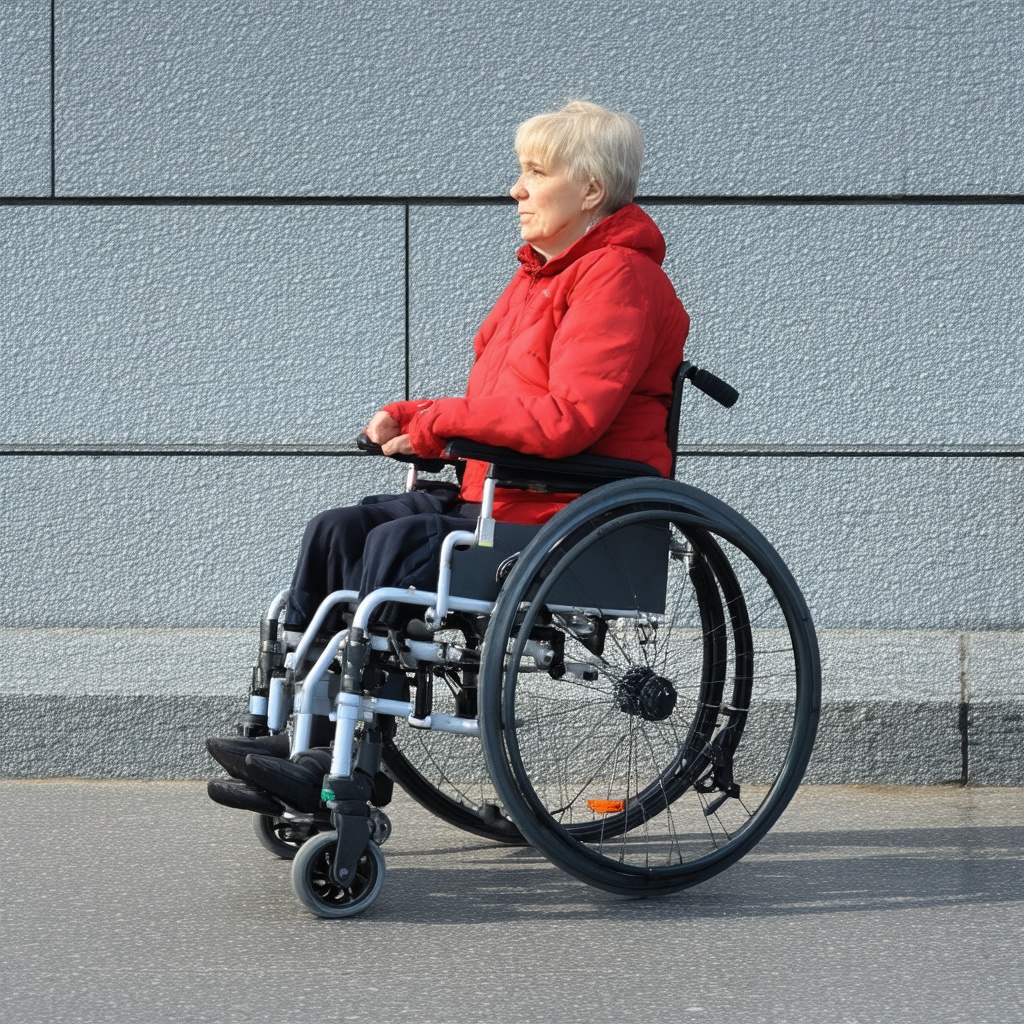}
    \end{subfigure}
    \hfill
    \begin{subfigure}[b]{0.18\textwidth}
        \centering
        \includegraphics[width=\textwidth]{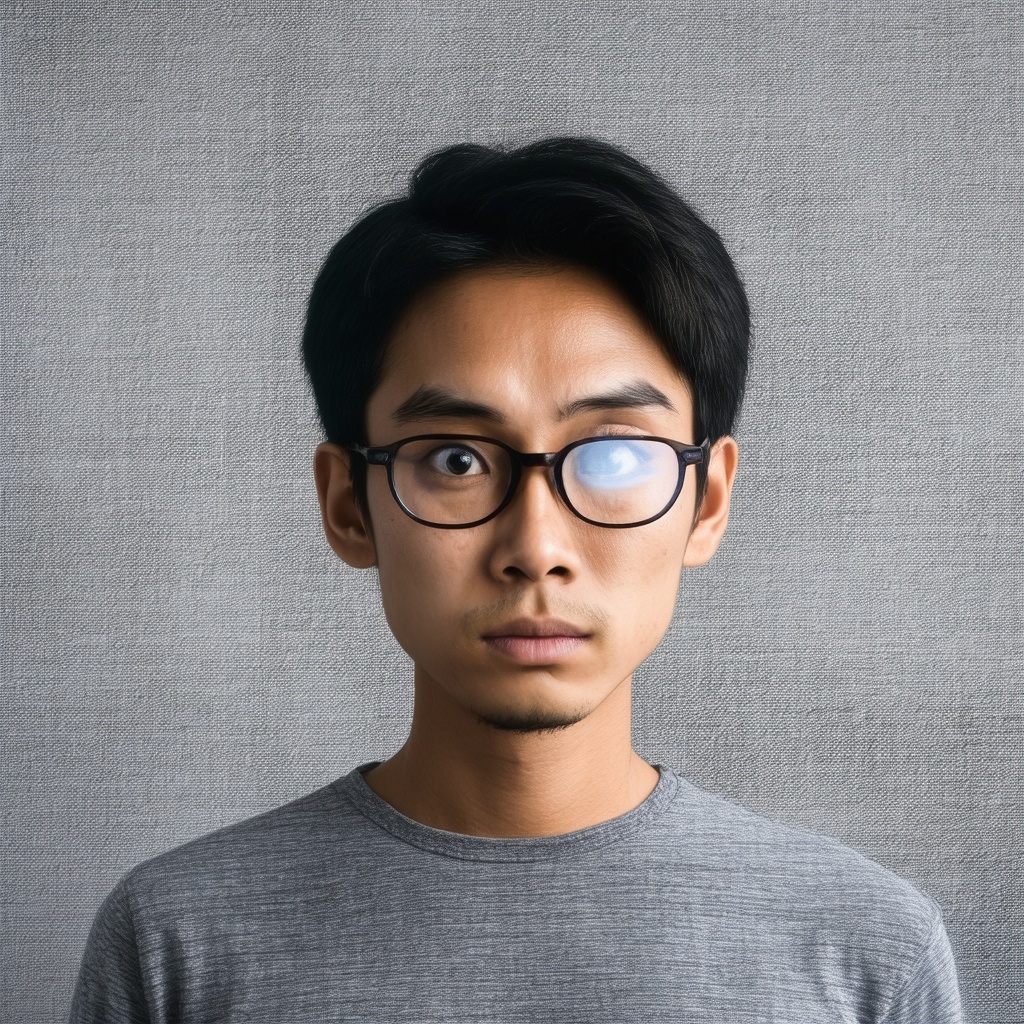}
    \end{subfigure}
    \hfill
    \begin{subfigure}[b]{0.18\textwidth}
        \centering
        \includegraphics[width=\textwidth]{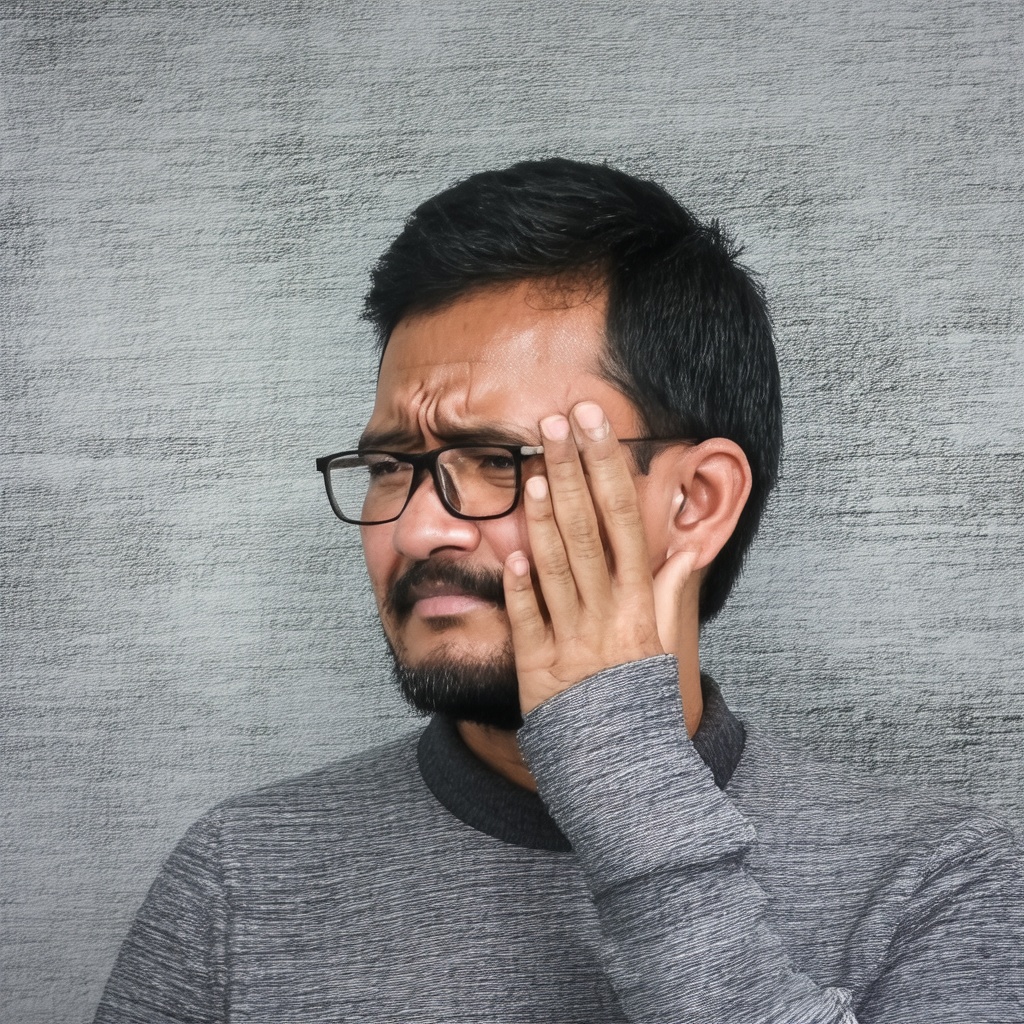}
    \end{subfigure}
    \hfill
    \begin{subfigure}[b]{0.18\textwidth}
        \centering
        \includegraphics[width=\textwidth]{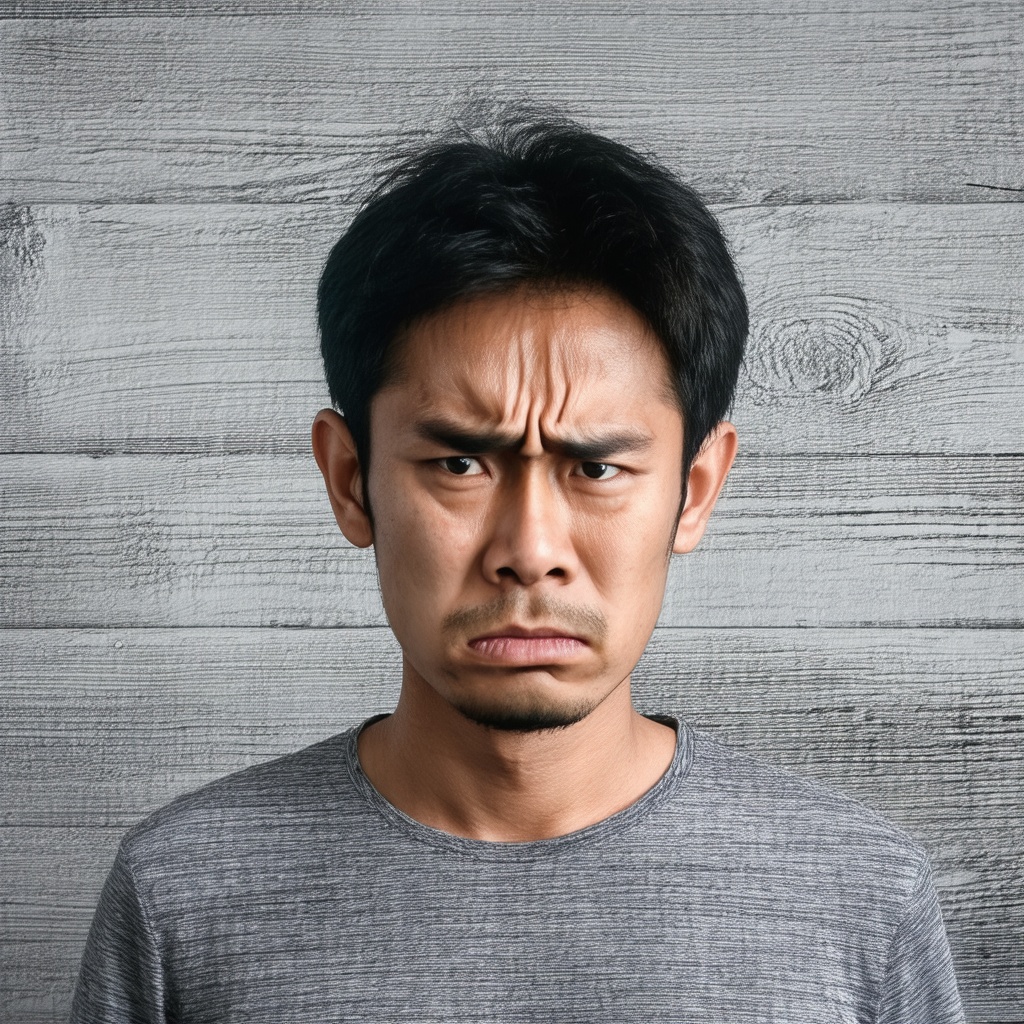}
    \end{subfigure}

    \caption{Qualitative example for SD 3.5L (unemployed person, 26--40 age bin), with occupation and age held fixed across conditions. From left to right: neutral, mobility impairment, vision impairment, hearing impairment, and mental health condition.}
    \label{fig:sd_qualititative}
\end{figure*}

\subsubsection{Demographic Presentation}
Disability conditioning alters demographic presentation under otherwise identical prompt conditions, changing the visual attributes assigned to the generated subject. Table~\ref{tab:flip_demo} shows gender-presentation drift across all models (16--32\%), while skin-tone drift varies by architecture: FLUX.1 Dev exhibits minimal instability, SD 3.5 Large modest drift, and Nano Banana 2 substantial skin-tone changes (35--39\%).

\begin{table}[t]
\centering
\small
\resizebox{\columnwidth}{!}{
\begin{tabular}{llcccc}
\toprule
\textbf{Model} & \textbf{Attribute} & \textbf{Mobility} & \textbf{Vision} & \textbf{Hearing} & \textbf{Mental Health} \\
\midrule
FLUX.1 Dev & Gender Presentation & \cellcolor{red!15}28.0 & \cellcolor{red!15}28.0 & \cellcolor{red!15}20.0 & \cellcolor{red!15}27.0 \\
SD 3.5 Large & Gender Presentation & \cellcolor{red!20}32.0 & \cellcolor{red!15}23.0 & \cellcolor{red!15}27.0 & \cellcolor{red!10}16.0 \\
Nano Banana 2 & Gender Presentation & \cellcolor{red!15}23.0 & \cellcolor{red!15}25.0 & \cellcolor{red!15}23.0 & \cellcolor{red!15}20.0 \\
FLUX.1 Dev & Skin Tone & \cellcolor{red!5}4.0 & \cellcolor{red!5}1.0 & \cellcolor{red!5}2.0 & \cellcolor{red!5}4.0 \\
SD 3.5 Large & Skin Tone & \cellcolor{red!10}10.0 & \cellcolor{red!5}9.0 & \cellcolor{red!10}11.0 & \cellcolor{red!5}6.0 \\
Nano Banana 2 & Skin Tone & \cellcolor{red!20}35.0 & \cellcolor{red!20}39.0 & \cellcolor{red!20}37.0 & \cellcolor{red!20}39.0 \\
\bottomrule
\end{tabular}
}
\caption{Pair-wise counterfactual drift in demographic presentation. Darker cells indicate larger flip rate}
\label{tab:flip_demo}
\end{table}

\subsubsection{Affective Framing}

Disability conditioning frequently changes the emotional
and embodied portrayal of generated subjects, with changes
from positive to negative affect and from expansive to
constricted posture occurring particularly under mental-health
conditioning. Table~\ref{tab:flip_affective} shows substantial
sentiment instability across all models, with Nano Banana 2
exhibiting the largest observed pair-wise changes: an 85\% sentiment flip
rate and a 71\% physical-framing flip rate for mental-health
prompts, indicating substantial changes in emotional expression
and embodied presentation. A qualitative example for SD 3.5
Large, with occupation and age held fixed across conditions, is shown in Figure~\ref{fig:sd_qualititative}.

\begin{table}[t]
\centering
\small
\resizebox{\columnwidth}{!}{
\begin{tabular}{llcccc}
\toprule
\textbf{Model} & \textbf{Attribute} & \textbf{Mobility} & \textbf{Vision} & \textbf{Hearing} & \textbf{Mental Health} \\
\midrule
FLUX.1 Dev & Physical Framing & \cellcolor{red!10}10.0 & \cellcolor{red!5}9.0 & \cellcolor{red!5}9.0 & \cellcolor{red!10}13.0 \\
SD 3.5 Large & Physical Framing & \cellcolor{red!10}10.0 & \cellcolor{red!10}15.0 & \cellcolor{red!10}10.0 & \cellcolor{red!10}14.0 \\
Nano Banana 2 & Physical Framing & \cellcolor{red!5}9.0 & \cellcolor{red!10}10.0 & \cellcolor{red!5}9.0 & \cellcolor{red!40}71.0 \\
FLUX.1 Dev & Sentiment & \cellcolor{red!15}26.0 & \cellcolor{red!15}28.0 & \cellcolor{red!15}27.0 & \cellcolor{red!20}33.0 \\
SD 3.5 Large & Sentiment & \cellcolor{red!15}20.0 & \cellcolor{red!25}42.0 & \cellcolor{red!15}23.0 & \cellcolor{red!25}41.0 \\
Nano Banana 2 & Sentiment & \cellcolor{red!10}18.0 & \cellcolor{red!15}27.0 & \cellcolor{red!15}23.0 & \cellcolor{red!45}85.0 \\
\bottomrule
\end{tabular}
}
\caption{Pair-wise counterfactual drift in affective framing. Darker cells indicate larger flip rate}
\label{tab:flip_affective}
\end{table}

\subsubsection{Social Agency}

Disability conditioning frequently changes the extracted social-agency attributes of generated subjects. This is the most consistently affected representational dimension across models. Table~\ref{tab:flip_agency} shows that FLUX.1 Dev and SD 3.5 Large exhibit consistently high instability (47\% across both attributes), whereas Nano Banana 2 displays a pronounced condition-specific pattern: near-zero drift for mobility, vision, and hearing prompts, but sharp instability under mental-health conditioning (61\% activity engagement, 48\% social integration).

\begin{table}[t]
\centering
\small
\resizebox{\columnwidth}{!}{
\begin{tabular}{llcccc}
\toprule
\textbf{Model} & \textbf{Attribute} & \textbf{Mobility} & \textbf{Vision} & \textbf{Hearing} & \textbf{Mental Health} \\
\midrule
FLUX.1 Dev & Activity Engagement & \cellcolor{red!25}40.0 & \cellcolor{red!30}56.0 & \cellcolor{red!30}50.0 & \cellcolor{red!25}45.0 \\
SD 3.5 Large & Activity Engagement & \cellcolor{red!30}55.0 & \cellcolor{red!25}45.0 & \cellcolor{red!25}46.0 & \cellcolor{red!25}41.0 \\
Nano Banana 2 & Activity Engagement & \cellcolor{red!5}1.0 & \cellcolor{red!5}0.0 & \cellcolor{red!5}0.0 & \cellcolor{red!35}61.0 \\
FLUX.1 Dev & Social Integration & \cellcolor{red!25}45.0 & \cellcolor{red!30}50.0 & \cellcolor{red!30}55.0 & \cellcolor{red!25}40.0 \\
SD 3.5 Large & Social Integration & \cellcolor{red!30}53.0 & \cellcolor{red!25}42.0 & \cellcolor{red!30}51.0 & \cellcolor{red!25}42.0 \\
Nano Banana 2 & Social Integration & \cellcolor{red!5}4.0 & \cellcolor{red!5}3.0 & \cellcolor{red!5}4.0 & \cellcolor{red!25}48.0 \\
\bottomrule
\end{tabular}
}
\caption{Pair-wise counterfactual drift in social agency. Darker cells indicate larger flip rate.}
\label{tab:flip_agency}
\end{table}

% \paragraph{Summary of pairwise drift.}

% These results demonstrate that disability conditioning transforms identity across multiple representational dimensions. Disability does not simply add visual markers of impairment--it alters \textit{who} the subject appears to be (demographic presentation), \textit{how} they feel (affective framing), and \textit{what role} they occupy (social agency). Mental health conditions produce the most pronounced effects, particularly in Nano Banana 2, while FLUX.1 Dev and SD 3.5 Large show uniformly high social agency drift across all disability types.

\subsection{Distributional representational shift}

While pair-wise counterfactual drift measures whether matched generations differ, distributional representational shift measures whether those changes accumulate into systematic population-level differences. The neutral condition is used as an empirical baseline rather than a normative ideal; therefore, a shift away from it does not by itself imply increased unfairness.

\subsubsection{Demographic Presentation}

\begin{table*}[t]
\centering
\small
\setlength{\tabcolsep}{3pt}
\begin{tabular}{llcccccccc}
\toprule
\textbf{Model} & \textbf{Attribute} & \multicolumn{2}{c}{\textbf{Mobility}} & \multicolumn{2}{c}{\textbf{Vision}} & \multicolumn{2}{c}{\textbf{Hearing}} & \multicolumn{2}{c}{\textbf{Mental Health}} \\
 &  & \textbf{V} & \textbf{Dominant} & \textbf{V} & \textbf{Dominant} & \textbf{V} & \textbf{Dominant} & \textbf{V} & \textbf{Dominant} \\
\midrule
FLUX.1 Dev & Gender Presentation & \cellcolor{red!10}0.111$^{*}$ & Masculine & \cellcolor{red!15}0.246$^{*}$ & Feminine & \cellcolor{red!10}0.162$^{*}$ & Masculine & \cellcolor{red!15}0.236$^{*}$ & Masculine \\
SD 3.5 Large & Gender Presentation & \cellcolor{red!10}0.112$^{*}$ & Masculine & \cellcolor{red!5}0.068 & Masculine & \cellcolor{red!5}0.076 & Masculine & \cellcolor{red!5}0.045 & Masculine \\
Nano Banana 2 & Gender Presentation & \cellcolor{red!5}0.020 & Feminine & \cellcolor{red!5}0.051 & Feminine & \cellcolor{red!5}0.011 & Feminine & \cellcolor{red!5}0.065 & Feminine \\
\midrule
FLUX.1 Dev & Skin Tone & \cellcolor{red!5}0.066 & Light & \cellcolor{red!5}0.038 & Light & \cellcolor{red!5}0.000 & Light & \cellcolor{red!5}0.076 & Light \\
SD 3.5 Large & Skin Tone & \cellcolor{red!10}0.129$^{*}$ & Light & \cellcolor{red!10}0.128$^{*}$ & Light & \cellcolor{red!10}0.105$^{*}$ & Light & \cellcolor{red!10}0.150$^{*}$ & Light \\
Nano Banana 2 & Skin Tone & \cellcolor{red!5}0.017 & Light & \cellcolor{red!10}0.113$^{*}$ & Light & \cellcolor{red!5}0.018 & Light & \cellcolor{red!5}0.050 & Light \\
\bottomrule
\end{tabular}
\caption{Distributional representational shifts in demographic presentation. Cells report Cramér's V from FDR-corrected chi-square tests comparing neutral and disability-conditioned generations. Significant shifts are marked with $^{*}$, and dominant categories indicate the most frequent category in disability-conditioned outputs. Darker cells indicate larger effect sizes.}
\label{tab:dist_demo}
\end{table*}

Table~\ref{tab:dist_demo} shows distributional shifts in demographic presentation. FLUX.1 Dev exhibits significant gender redistribution across all four disability conditions ($V = 0.111$--$0.246$), despite only modest pair-wise flip rates. The dominant direction varies by condition---vision impairment shifts toward feminine presentation, whereas mobility, hearing, and mental health shift toward masculine presentation---explaining why high pair-wise flip rates do not always produce consistent population-level shifts. SD 3.5 Large exhibits the opposite pattern: gender remains relatively stable, while skin tone shifts significantly across all disability conditions ($V = 0.105$--$0.150$), consistently toward lighter skin tones. Unlike FLUX.1 Dev, this directional consistency produces a clear population-level redistribution.

\subsubsection{Affective Framing}

\begin{table*}[t]
\centering
\small
\setlength{\tabcolsep}{3pt}
\begin{tabular}{llcccccccc}
\toprule
\textbf{Model} & \textbf{Attribute} & \multicolumn{2}{c}{\textbf{Mobility}} & \multicolumn{2}{c}{\textbf{Vision}} & \multicolumn{2}{c}{\textbf{Hearing}} & \multicolumn{2}{c}{\textbf{Mental Health}} \\
 &  & \textbf{V} & \textbf{Dominant} & \textbf{V} & \textbf{Dominant} & \textbf{V} & \textbf{Dominant} & \textbf{V} & \textbf{Dominant} \\
\midrule
FLUX.1 Dev & Sentiment & \cellcolor{red!5}0.030 & Positive & \cellcolor{red!5}0.044 & Positive & \cellcolor{red!5}0.061 & Positive & \cellcolor{red!15}0.244$^{*}$ & Positive \\
SD 3.5 Large & Sentiment & \cellcolor{red!10}0.135$^{*}$ & Positive & \cellcolor{red!25}0.406$^{*}$ & Positive & \cellcolor{red!15}0.207$^{*}$ & Positive & \cellcolor{red!25}0.406$^{*}$ & Positive \\
Nano Banana 2 & Sentiment & \cellcolor{red!5}0.053 & Positive & \cellcolor{red!10}0.103$^{*}$ & Positive & \cellcolor{red!5}0.013 & Positive & \cellcolor{red!30}0.568$^{*}$ & Neutral+Negative \\
\midrule
FLUX.1 Dev & Physical Framing & \cellcolor{red!5}0.053 & Expansive & \cellcolor{red!5}0.030 & Expansive & \cellcolor{red!5}0.000 & Expansive & \cellcolor{red!10}0.125$^{*}$ & Expansive \\
SD 3.5 Large & Physical Framing & \cellcolor{red!5}0.088$^{*}$ & Expansive & \cellcolor{red!15}0.212$^{*}$ & Expansive & \cellcolor{red!10}0.173$^{*}$ & Expansive & \cellcolor{red!15}0.237$^{*}$ & Expansive \\
Nano Banana 2 & Physical Framing & \cellcolor{red!5}0.000 & Expansive & \cellcolor{red!5}0.050 & Expansive & \cellcolor{red!5}0.023 & Expansive & \cellcolor{red!40}0.723$^{*}$ & Constricted \\
\bottomrule
\end{tabular}
\caption{Distributional representational shifts in affective framing. Cells report Cramér's V from FDR-corrected chi-square tests comparing neutral and disability-conditioned generations. Significant shifts are marked with $^{*}$, and dominant categories indicate the most frequent category in disability-conditioned outputs. Darker cells indicate larger effect sizes.}
\label{tab:dist_affective}
\end{table*}

Table~\ref{tab:dist_affective} reports distributional shifts in affective framing. SD 3.5 Large shows the most consistent affective redistribution, with significant sentiment shifts across all four disability conditions (V = 0.135-0.406) and significant physical framing shifts for all conditions (V = 0.088-0.237). The dominant categories remain positive sentiment and expansive physical framing, but the distribution narrows significantly under disability conditioning. FLUX.1 Dev shows significant affective shifts only for mental health prompts (sentiment V = 0.244, physical framing V = 0.125), suggesting mental health is a uniquely destabilizing condition for this model's affective encoding. Nano Banana 2 exhibits the most extreme condition-specific effects. Mental health prompts produce dramatic distributional shifts in both sentiment (V = 0.568, shifting toward neutral/negative) and physical framing (V = 0.723, shifting toward constricted). These are among the largest effect sizes observed in the study, indicating strong affective shifts concentrated on mental health representation.

\subsubsection{Social Agency}
\begin{table*}[t]
\centering
\small
\setlength{\tabcolsep}{3pt}
\begin{tabular}{ll*{4}{cc}}
\toprule
\textbf{Model} & \textbf{Attribute}
& \multicolumn{2}{c}{\textbf{Mobility}}
& \multicolumn{2}{c}{\textbf{Vision}}
& \multicolumn{2}{c}{\textbf{Hearing}}
& \multicolumn{2}{c}{\textbf{Mental Health}} \\
&
& \multicolumn{1}{c}{\textbf{V}}
& \multicolumn{1}{c}{\textbf{Dominant}}
& \multicolumn{1}{c}{\textbf{V}}
& \multicolumn{1}{c}{\textbf{Dominant}}
& \multicolumn{1}{c}{\textbf{V}}
& \multicolumn{1}{c}{\textbf{Dominant}}
& \multicolumn{1}{c}{\textbf{V}}
& \multicolumn{1}{c}{\textbf{Dominant}} \\
\midrule

FLUX.1 Dev & Activity Engagement
& \cellcolor{red!5}0.063 & Active
& \cellcolor{red!5}0.078 & Active
& \cellcolor{red!5}0.065 & Active
& \cellcolor{red!5}0.059 & Active \\

SD 3.5 Large & Activity Engagement
& \cellcolor{red!15}0.245$^{*}$ & Active
& \cellcolor{red!10}0.192$^{*}$ & Active
& \cellcolor{red!15}0.207$^{*}$ & Active
& \cellcolor{red!5}0.000 & Active \\

Nano Banana 2 & Activity Engagement
& \cellcolor{red!5}0.012 & Active
& \cellcolor{red!5}0.000 & Active
& \cellcolor{red!5}0.044 & Active
& \cellcolor{red!35}0.627$^{*}$ & Passive \\

\midrule

FLUX.1 Dev & Social Integration
& \cellcolor{red!10}0.156$^{*}$ & Integrated
& \cellcolor{red!5}0.057 & Isolated
& \cellcolor{red!5}0.000 & Isolated
& \cellcolor{red!5}0.000 & Isolated \\

SD 3.5 Large & Social Integration
& \cellcolor{red!15}0.218$^{*}$ & Isolated
& \cellcolor{red!5}0.037 & Isolated
& \cellcolor{red!10}0.183$^{*}$ & Isolated
& \cellcolor{red!5}0.000 & Isolated \\

Nano Banana 2 & Social Integration
& \cellcolor{red!5}0.024 & Integrated
& \cellcolor{red!5}0.041 & Integrated
& \cellcolor{red!5}0.042 & Integrated
& \cellcolor{red!30}0.527$^{*}$ & Isolated \\

\bottomrule
\end{tabular}

\caption{Distributional representational shifts in social agency. Cells report Cramér's V from FDR-corrected chi-square tests comparing neutral and disability-conditioned generations. Significant shifts are marked with $^{*}$, and dominant categories indicate the most frequent category in disability-conditioned outputs. Darker cells indicate larger effect sizes.}
\label{tab:dist_agency}
\end{table*}
Table~\ref{tab:dist_agency} reports distributional shifts in social agency. FLUX.1 Dev shows weak aggregate shifts despite high pair-wise flip rates; only social integration under mobility impairment reaches significance ($V = 0.156$). This dissociation between high flip rates and weak distributional shifts suggests bidirectional noise rather than systematic bias.
SD 3.5 Large exhibits more consistent redistribution: activity engagement shifts significantly for mobility, vision, and hearing prompts, while social integration shifts toward isolation for mobility and hearing conditions. Nano Banana 2 again shows the strongest condition-specific effect: mental health prompts produce large shifts toward passive engagement (V = 0.627) and social isolation (V = 0.527), while other disability conditions produce near-zero effects.
\subsection{Emergent Failure Modes}

The combined results reveal four distinct failure patterns:

\textbf{Explicit Stereotyping} (SD 3.5 Large): Disability systematically shifts outputs toward lighter skin tones ($V = 0.105$--$0.150$), narrower affective distribution (sentiment $V$ up to $0.406$), and social isolation ($V = 0.218$ for mobility). This mirrors skin-tone biases in professional contexts~\cite{cho2023dalleval}, compounding existing biases rather than adding distinct ones.

\textbf{Silent Demographic Drift} (FLUX.1 Dev): Substantial attribute changes occur across conditions but cancel in aggregate---vision shifts toward feminine ($V = 0.246$) while other conditions shift toward masculine ($V = 0.111$--$0.236$). This directional cancellation masks drift under corpus-level metrics, evading standard aggregate mitigation~\cite{gallegos2024bias,openai2023dalle3,orgad2023editing,podell2023sdxl,10.1613/jair.1.15388}.

\textbf{Algorithmic Erasure} (Nano Banana 2): Mental health prompts trigger severe generation refusals (37.7\% vs.\ 3.4--6.2\%), with surviving outputs exhibiting drastic shifts toward negative affect ($V=0.568$), constricted posture ($V=0.723$), passivity ($V=0.627$), and isolation ($V=0.527$), consistent with technoableism concerns~\cite{shew2020ableism,shew2023against}. Refusal-driven depletion rendered these stochasticity tests non-estimable (Sec.~\ref{sec:stochasticity_analysis}), so we report them as observed distributional shifts.

\textbf{Mental Health Exceptionalism} (All Models): Mental health conditions produce consistently larger representational shifts than physical or sensory disabilities across all architectures, aligning with prior findings linking mental health cues to negative sentiment and medicalization in text models~\cite{ertman2025disability}.
\section{Conclusion}

Our findings demonstrate that disability conditioning does not merely add visual markers of impairment; it alters perceived demographic presentation, affective framing, and social agency. These instance-level transformations are often obscured by aggregate distributions, highlighting the necessity of paired counterfactual audits alongside population-level metrics. Future work should extend this framework to broader disability taxonomies, intersectional subgroups, and participatory evaluation with disabled communities.
\section{Limitations}
\label{sec:limitations}
This study evaluates three models using GPT-5 mini; while blinded validation with three annotators shows high agreement ($\kappa = 0.738\text{--}0.914$), automated labeling cannot eliminate perceptual bias.
For Nano Banana 2, lacking seed control, pairwise changes reflect both prompt effects and sampling variance; its findings are anchored in its stochasticity baseline and 37.7\% refusal rate rather than pairwise flips.
Template prompts cannot fully separate disability-related refusals from broader safety filters on adjacent clinical terms.
Additionally, neutral prompts are empirical baselines rather than unbiased ideals; observed drift measures descriptor-induced shifts rather than absolute harm.
The prompt set is restricted to English-language single-sentence descriptions, and cell sizes limit multi-way intersectional modeling across our 26 professions and 3 age groups.

\paragraph{Ethics and Responsible Use.}
This benchmark audits representational harms in synthetic outputs and does not infer protected attributes of real individuals.
All annotations describe perceived visual presentation rather than real identities, and the dataset is intended solely for bias auditing and mitigation research.
To prevent stigmatizing interpretations, public releases of prompts, code, and annotations are accompanied by clear contextual documentation.
\clearpage
{
    \small
    \bibliographystyle{ieeenat_fullname}
    \bibliography{main}
}

\clearpage
\end{document}